\ifdefined\XeTeXrevision\else
  \pdfoutput=1
\fi
\documentclass[10pt,twocolumn,letterpaper]{article}
\usepackage[pagenumbers]{cvpr}
\usepackage[T1]{fontenc}
\usepackage[utf8]{inputenc}
\usepackage{microtype}
\usepackage{mathtools}
\usepackage{tabularx}
\usepackage{colortbl}
\usepackage{multirow}
\usepackage{enumitem}
\usepackage{tikz}
\usetikzlibrary{arrows.meta,positioning,calc,fit,backgrounds}
\definecolor{cvprblue}{rgb}{0.21,0.49,0.74}
\definecolor{evidenceblue}{HTML}{EAF2FB}
\definecolor{decisiongreen}{HTML}{EAF5EE}
\definecolor{warningamber}{HTML}{FFF4DF}
\newcommand{\method}{CARIO}
\newcommand{\methodlong}{Coding Agents with Robotic Interfaces for Operations}
\newcommand{\papertitle}{CARIO: Coding Agents for Long-Horizon Mobile Manipulation}
\setlist[itemize]{leftmargin=*,itemsep=2pt,topsep=3pt}
\setlist[enumerate]{leftmargin=*,itemsep=2pt,topsep=3pt}

\definecolor{tablerow}{HTML}{EFF4F8}
\definecolor{tablemuted}{HTML}{4D5966}
\newcommand{\tableformat}{\renewcommand{\arraystretch}{1.16}\setlength{\tabcolsep}{5pt}}

\newcommand{\tablenotes}[1]{\par\vspace{4pt}\begin{minipage}{\linewidth}\footnotesize\raggedright #1\end{minipage}}

\newcolumntype{L}{>{\raggedright\arraybackslash}X}
\newcolumntype{R}{>{\raggedleft\arraybackslash}X}

\newcommand{\balanceparagraphend}{%
  {\setlength{\parfillskip}{0pt plus 0.22\linewidth}\par}%
}

\newcommand{\maintableformat}{\small\tableformat\setlength{\tabcolsep}{3pt}}
\usepackage[pagebackref,breaklinks,colorlinks,allcolors=cvprblue]{hyperref}

\def\confName{CVPR}
\def\confYear{2027}
\title{\papertitle}
\author{%
Honglei Jin$^{1,2}$\quad
Haoyang Yu$^{1,2}$\quad
Wenshuo Chen$^{2}$\quad
Haozhe Jia$^{1,2}$\quad
Cheng Liu$^{1,2}$\\
Changyuan Wang$^{1}$\quad
Zhuyu Qian$^{1,2}$\quad
Yuan Zhang$^{1}$\quad
Fei Xu$^{1}$\quad
Debang Zhang$^{1,2}$\\
Pinhan Fu$^{1}$\quad
Yutao Yue$^{2,\dagger}$\quad
Xianda Guo$^{1,\dagger}$\\[0.3em]
{\normalsize $^{1}$D-Star Robotics\qquad
$^{2}$The Hong Kong University of Science and Technology (Guangzhou)\qquad
$^{\dagger}$Corresponding authors}}
\AtBeginDocument{\hypersetup{pdftitle={\papertitle},
  pdfauthor={Honglei Jin, Haoyang Yu, Wenshuo Chen, Haozhe Jia, Cheng Liu, Changyuan Wang, Zhuyu Qian,
  Yuan Zhang, Fei Xu, Debang Zhang, Pinhan Fu, Yutao Yue, Xianda Guo}}}
\makeatletter\providecommand\@LN[2]{}\makeatother

\begin{document}
\AddToShipoutPicture*{\AtTextUpperLeft{%
  \put(0,4){%
    \includegraphics[width=143pt]{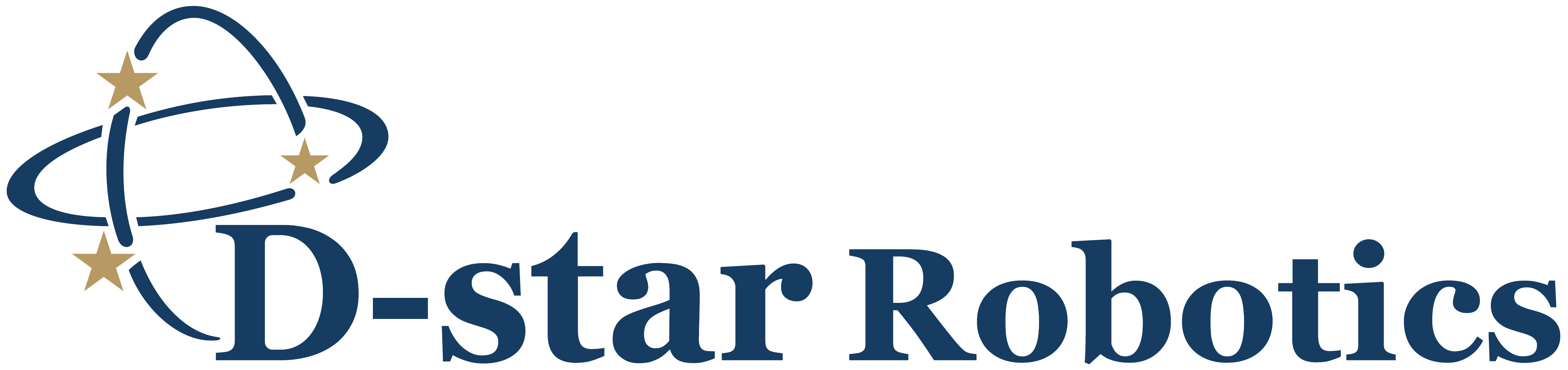}}%
  \put(0,-13){\color{cvprblue!70}\rule{\textwidth}{0.4pt}}%
}}
\twocolumn[{%
\renewcommand\twocolumn[1][]{#1}%
\maketitle
\vspace{-18pt}
\begin{center}
\captionsetup{type=figure}
\includegraphics[width=\textwidth,trim={0 14.5bp 1bp 50bp},clip]{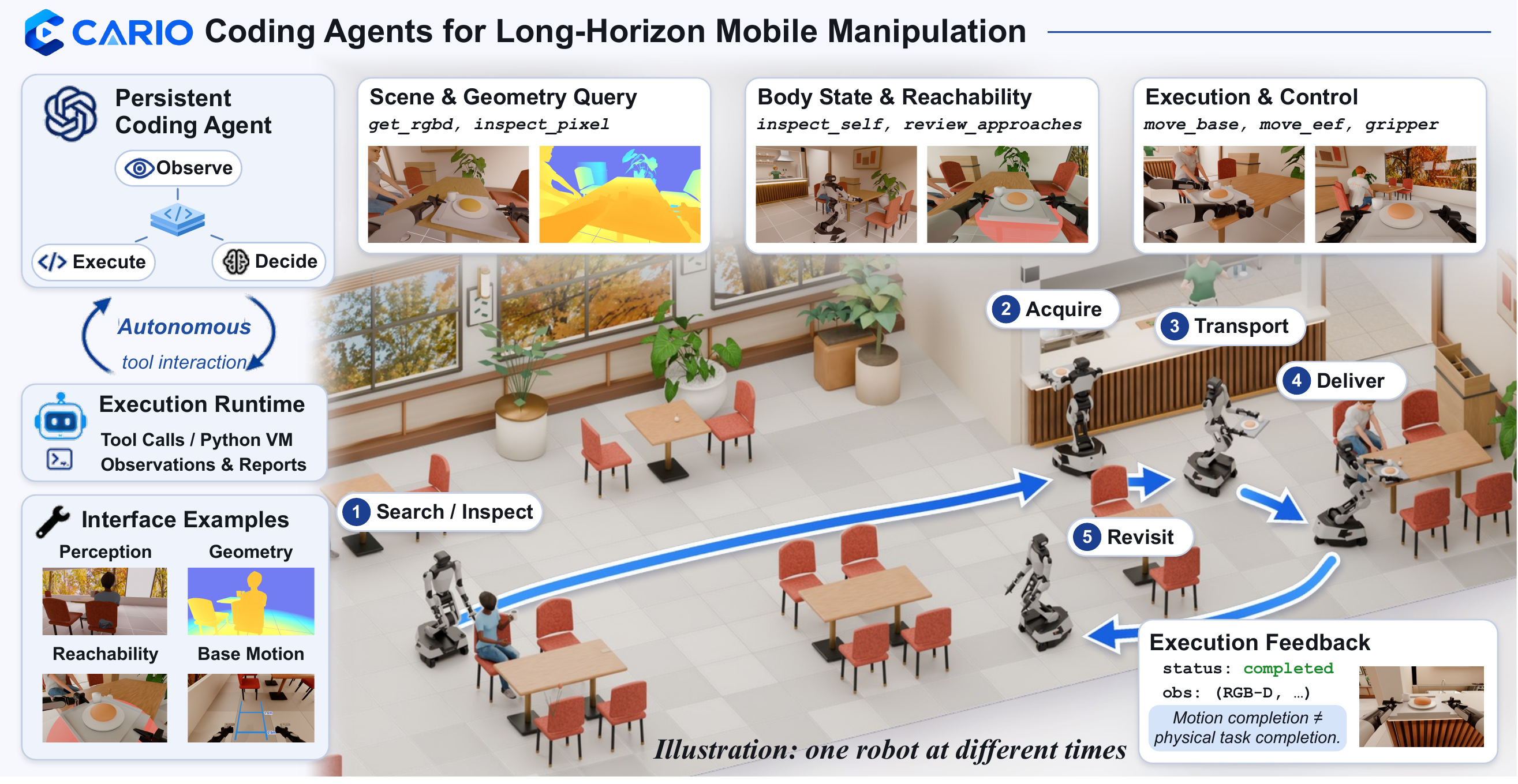}
\captionof{figure}{\textbf{Overview of CARIO.}
In one persistent session, the coding agent requests observations and issues
robot tool calls or Python programs. The runtime executes them and returns
observations and motion reports. The tools cover scene and geometry
queries, checks on the robot's state and motion feasibility, and commands for motion control.}
\label{fig:overview}
\end{center}

}]
\begin{abstract}
Coding agents built on multimodal large models pursue a goal over many turns
by inspecting state, calling tools, and writing programs. Robot systems that
use such agents usually add extra structure around them, such as
staged workflows, skill libraries, or separate agents that build tools, and it
remains unclear how far a general coding agent can go on its own. We study a
design we call \emph{simple agent, strong tools} and present \method{}
(\methodlong{}), in which a general-purpose coding agent serves as the
high-level closed-loop policy for long-horizon mobile manipulation.
Support for the robot is placed in the tools, which provide visual
observation, queries of scene geometry and robot posture, motion control, and
execution feedback. In a persistent session, the agent chooses its next observation,
action, or Python program based on execution results. Without demonstrations or robot-specific model
training, \method{} reaches mean task progress of 0.681 on 50 BEHAVIOR
episodes, compared with 0.520 for a baseline coding agent that uses the same
model and hand-written task procedures. With identical tools, it also outperforms a fixed write--execute--debug
workflow. On a real wheeled dual-arm robot, the same agent completes a multi-stage
collection-and-delivery task in each of three runs, and it also handles a
simulated restaurant. These results suggest that, with suitable robot tools,
a general coding agent can carry out long-horizon mobile manipulation. Project page: \href{https://www.dstarai.com/cario/}{\texttt{\footnotesize www.dstarai.com/cario/}}
\end{abstract}

\section{Introduction}
\label{sec:introduction}
Long-horizon mobile manipulation is more than producing a sequence of
actions. Target positions measured before the base moves no longer apply
after it moves; a target can lie outside the arm's reach from the current
base pose; a commanded lift can reach its target pose while the object stays
on the floor (Fig.~\ref{fig:real-interaction}), and if the miss goes
unnoticed it carries into transport and placement; and after an interruption
or failure, the scene has already changed, so the original plan cannot
simply be replayed. A robot that completes such tasks must observe, act,
check the physical outcome, and adjust, many times within one episode.

General coding agents already work this way in software: they inspect the
current state, call tools, run programs, and choose the next step from the
results~\cite{react,sweagent}. Robot systems built on large models usually
place more structure around the model: they select pretrained
skills~\cite{saycan}, compose perception and control APIs into
programs~\cite{codeaspolicies}, or generate objectives for motion
planners~\cite{voxposer,rekep}. Recent robot coding agents bring the
software loop to robot control~\cite{capx,agentaspolicy,roboharness}, and
several add a separate tool-building agent, skill libraries accumulated
across tasks, or workflows organized around learned control
policies~\cite{urai,aspire,embodiedevo,racap,harnessvla,cracking}. We ask a
different question: if the robot-specific effort goes into the interface
instead of a planner or workflow, how far can a general coding agent carry
long-horizon mobile manipulation?

We answer it with \method{}, built on a design we summarize as \emph{simple
agent, strong tools}. \emph{Simple} refers to the high-level organization:
we add no robot-specific planner, fixed staged workflow, or cross-task skill
library, and the agent itself decides when to observe, act, or write a
Python program. \emph{Strong} refers to robot tools that provide the
measurements, feasibility information, and execution feedback the agent
needs to make informed decisions. We keep the common split between
high-level decisions and low-level control: task choice, action
composition, and judging physical outcomes stay with the agent, and
low-level controllers execute the motion.\balanceparagraphend

The interface exposes perception, geometry and body queries, motion
control, and execution feedback as tools that the agent calls directly or
from the Python programs it writes. After moving, the agent can measure
target positions in the robot's current base frame; before acting, it can
preview candidate postures and approaches for reachability; after acting, it
judges the outcome from motion reports and the images returned with each
action. After an interruption or failure, the runtime returns the reached
endpoint and the execution record instead of replaying the program, so the
agent continues from the actual state. Each tool builds on established
perception and control techniques and exposes its result as a call the agent
makes when it needs it.

Without task demonstrations or robot-specific model training, \method{}
reaches mean task progress $Q=0.681$ on 50 BEHAVIOR episodes and completes
25 of them, against $0.520$ and 20 for RoboHarness with the same model,
although RoboHarness receives hand-written procedures for most tasks. On ten
shared instances under identical tools, replacing the agent's own choice of
queries, actions, and programs with a fixed write--execute--debug workflow
lowers $Q$ from 0.878 to 0.702, and removing images returned after actions
or geometry queries lowers it to 0.644 and 0.725, even though the
underlying sensor data remain available. Execution traces show where the
effort goes: 48\% of tool calls and 67\% of simulated steps adjust the hand,
gripper, and joints while checking the result. With this checking, \method{}
keeps adding successes until the end of the step budget, whereas RoboHarness
stops gaining after 84\% of it; recovering failed grasps is the main
remaining difficulty. On a real wheeled dual-arm robot, the same
agent gathers scattered fruit into a basket and then carries the loaded
basket to a shelf, completing the task in each of three runs without human
intervention (Sec.~\ref{sec:real-robot}). In a simulated restaurant, it also
handles conditional orders and task switching, where the work to do emerges
from observation and interaction~\cite{tidybot,initiative}.

Our contributions are as follows:
\begin{itemize}
\item \emph{Design:} \emph{simple agent, strong tools}, realized in
\method{}, in which a general coding agent serves as the high-level policy
for long-horizon mobile manipulation without robot-specific planners, staged
workflows, or skill libraries.
\item \emph{Interface:} a robot interface for coding agents that exposes
perception, geometry and body queries, motion control, and execution
feedback as tools callable directly or from Python; moving from a simulated
to a real robot changes only the tool implementations.
\item \emph{Evaluation:} a BEHAVIOR comparison, controlled tool and workflow
ablations, trace analysis, and real-robot and restaurant studies, showing
that a general coding agent with these tools can carry out long-horizon
mobile manipulation in simulation and on hardware.
\end{itemize}

\section{Related Work}
\label{sec:related}

\paragraph{End-to-end robot policies.}
End-to-end robot learning seeks a single policy that generalizes across
tasks, environments, and embodiments. Earlier visuomotor policies were
commonly trained per task~\cite{diffusionpolicy}. Larger robot datasets then enabled
multi-task and cross-embodiment policies~\cite{rt1,octo,oxe}.
Vision-language-action (VLA) models transfer web-scale vision-language
knowledge to control, predicting discretized action
tokens~\cite{rt2,openvla}, continuous action chunks~\cite{pi0,pi05,gr00t,rdt},
or interleaved reasoning and action tokens~\cite{g05}, and SERF gives a
long-horizon mobile manipulation policy a shared representation of the
environment and the robot~\cite{serf}. Adapting these policies to new tasks or
embodiments can still require additional task-specific data and
fine-tuning~\cite{openvla,pi0}.
Long-horizon tasks that
span many stages and locations, as in BEHAVIOR-1K, RoboDojo, and
RoboCasa365~\cite{behavior1k,robodojo,robocasa365}, are especially hard: in
the 2025 BEHAVIOR Challenge, the leading solutions adapt VLA models with the
challenge demonstrations and fully complete only about 12\% of the hidden
test episodes~\cite{rlc2025,comet2025}. CARIO instead uses a general-purpose
coding agent as the high-level policy, with no task demonstrations or
additional task-specific model training. We report these end-to-end policies
as published references on the same BEHAVIOR tasks.\balanceparagraphend

\paragraph{LLMs for robotics.}
A line of work uses large language models (LLMs) for high-level decisions
while pretrained skills or motion planners handle control. LLMs plan over
skill affordances, 3D scene graphs, or symbolic
representations~\cite{saycan,sayplan,uniplan,tgpo}, or write code that
composes perception and control APIs, 3D value maps, or keypoint
constraints~\cite{codeaspolicies,voxposer,rekep}. Execution feedback enters
through replanning~\cite{innermonologue,replan} or through failure explanation
and recovery~\cite{reflect,agentchord}, and mobile and service settings
include pick-and-drop, tidying by user preference, evolving restaurant tasks,
and proactive assistance~\cite{okrobot,tidybot,evolvingtasks,initiative}. In
these systems, feedback is checked inside one generated program or used to
replan between steps. Inner Monologue already applies the latter to
long-horizon mobile manipulation in a real kitchen. We study how a general
coding agent chooses queries, actions, and programs over long
executions, and test the roles of its robot tools and interaction organization
in controlled experiments. Our restaurant setting further requires deriving
specific work from a general service role.

\paragraph{Agents for robotics.}
LLM agents interleave reasoning and actions over many turns. Coding agents
such as SWE-agent repeatedly inspect state, execute code, and revise from
tool feedback~\cite{react,sweagent}. Robot systems that carry this loop into
physical control differ in what the agent builds at runtime and retains
across episodes. Some act directly through code or primitive
commands~\cite{capx,robodawn,agentaspolicy}. Agent as Policy, for example,
drives a physical robot with programs written at runtime and revised from
physical feedback. Others build reusable tools or skills: URAI separates an
agent that builds tools from one that executes them~\cite{urai}, and Voyager, ASPIRE,
EmbodiedEvo, RHO, and RACaP accumulate skill libraries or search and evolve
policy APIs~\cite{voyager,aspire,embodiedevo,rho,racap}. A third group
orchestrates learned motor policies within agentic
loops~\cite{pigey,harnessvla,cracking}. Concurrent with our work, RoboHarness
gives coding agents a control interface based on vision and geometry, reports results on
BEHAVIOR tasks with hand-written procedures for each task, and releases Python tools and
skills~\cite{roboharness}. Most of these systems are
evaluated on tabletop benchmarks~\cite{libero,robotwin2,robodojo}, and few
report long-horizon household tasks on BEHAVIOR-1K or
RoboCasa365~\cite{aspire,harnessvla,cracking,roboharness}. CARIO uses a
general-purpose coding agent online with a fixed set of robot tools, without
an agent that builds tools or a skill library carried across episodes. Its
effort on the robot side goes into the tools, and we ask which queryable capabilities,
such as geometry measurement and body inspection, let the agent continue
across locations and partially completed operations, and examine how its
decisions interact with the state the robot reaches.

\section{\method{}: A Coding Agent with Robot Tools}
\label{sec:method}
CARIO connects a general-purpose coding agent to a robot through structured
tool calls and executable Python programs (Figure~\ref{fig:overview}).
Responsibilities are divided among three parts. The agent is the high-level
closed-loop policy: it decides what to sense, what to do, and when the task
is done. The runtime dispatches requests, enforces the interface contracts of
Sec.~\ref{sec:runtime}, and returns what happened. The controllers track the
requested motions. No planner, staged workflow, or skill library is added on
the agent side. We use clearing a dining table as a running example: locate
a dish, pick it up, carry it to a destination, place it, and return for the
remaining work.

\subsection{The Coding Agent as the High-Level Policy}
\label{sec:agent}
The agent, Codex with a frozen GPT-6-Astra model, receives the
instruction, tool documentation, current observations, its conversation
history, and workspace files. Near 200k input tokens, the history is
compacted into a summary; the scene, files, and Python state persist. The tools and runtime do
not depend on the model, which reaches them only through standard tool calls
and Python.

We use a general coding agent because long software tasks already require
what long robot tasks require: inspecting state, running code, reading
errors, and trying again. CARIO supplies robot counterparts of these
operations instead of a robot-specific planner.

The agent also controls how it interacts with the robot. At each turn it
may issue a robot request directly or through Python it writes. It
may request an image or a measurement at any point, revise or rerun its own
code, return to unfinished work, and decide when to finish. A fixed workflow
removes some of these choices, for example by requiring every robot request
to belong to a predefined code block that runs once. Section~\ref{sec:ablations}
compares the two under the same tools.

\subsection{Robot Tools as Agent Capabilities}
\label{sec:robot-tools}
The tools give the agent three capabilities that a language model lacks on
its own, used in whatever order the situation requires.
\emph{Physical grounding} lets the agent query the current scene instead of
relying on remembered coordinates: \texttt{inspect\_pixel(camera,u,v)}
returns the surface point at a pixel the agent selects, in the robot's
current base frame, and physical scans reacquire a work area after travel.
\emph{Embodiment awareness} exposes the robot's own state and kinematic
feasibility before motion: measured joint posture, \texttt{preview\_posture}
for candidate joint angles, and \texttt{review\_approaches} for candidate
hand waypoints, which report reachability and joint margins.
\emph{Execution feedback} reports what a motion did, including tracking,
interruption, and the reached endpoint, together with fresh images after
each action. Each capability addresses a failure that the model cannot
detect from text alone: a coordinate that became stale after base motion,
a target outside the arm's reach, and a motion that completed without
achieving its purpose.\balanceparagraphend

The action interface provides base velocity segments, end-effector pose
requests, gripper commands, bounded joint adjustments, and waiting.
\texttt{navigate\_base(vx,vy,wz,steps)} executes one bounded velocity
segment, and the agent chooses the path as a sequence of segments. The B1K
backend tracks hand poses through a bounded dual-arm/trunk QP, separately
from base motion. At the dining table, the agent selects a visible point on
the dish, queries its position, previews the resulting posture, and requests
the approach. After moving the base it queries again, because the view and
the base frame have changed. Appendix~\ref{sec:tool-catalog} lists each tool's arguments and
outputs.\balanceparagraphend

\subsection{Execution Runtime and Interface Contracts}
\label{sec:runtime}
\begin{figure}[t]
\centering
\includegraphics[width=\columnwidth]{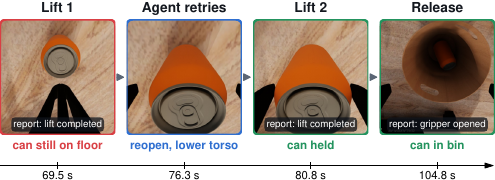}
\caption{\textbf{Example of an empty grasp in simulation} (trash
collection, instance 306; right-wrist camera). Both lifts are reported as
completed, but only the second holds the can. The agent sees in the image
that the can is still on the floor, reopens the gripper, lowers its torso,
closes the gripper again, and repeats the lift.
Figure~\ref{fig:recorded-timeline} gives a longer view of the same episode.}
\label{fig:real-interaction}
\end{figure}

The agent reaches the robot in two ways: a structured request through
\texttt{robot(method, arguments\_json)}, or Python submitted through
\texttt{python\_vm}, where a program can call robot APIs, inspect returned
values, and combine operations with branches or loops. Both paths share one
registry that validates requests, generates documentation, and returns
reports in one format. When a program is submitted, the runtime closes the
current planning turn and executes it in the episode VM. Model planning
pauses while the physical state and the episode clock continue, and the
conversation resumes with program output, reports, and observations.
The runtime enforces four contracts.

\emph{Current grounding.} Each request is bound to the latest observation
and base frame, and every pose is expressed in the declared base frame.\balanceparagraphend

\emph{Checks before motion.} The registry validates each request before
execution, and kinematic previews expose infeasible targets. A rejected
request returns its reason instead of moving the robot. The same checks
apply to calls made from Python, so a program cannot issue a request that a
structured call would reject.\balanceparagraphend

\emph{Reports, not verdicts.} A report states what the controller did; it
does not claim that the step achieved its purpose. After a lift, a reached
end-effector target describes the hand motion, while only a wrist image
shows whether the dish is held. A completed motion is therefore never
treated as an acquired object; Fig.~\ref{fig:real-interaction} shows a
recorded case.

\emph{No automatic replay.} If a motion is interrupted or a program fails,
the runtime returns the reached endpoint and the record of the partial
execution, and it does not replay the program, because earlier actions may
already have changed the scene. When an object holds a hand against a joint
limit, the limit guard still allows the gripper to open, so the agent can
free the hand and try another approach.

The online actor sees only onboard sensing, public interactions, execution
reports, and its episode workspace. Hidden simulator object poses,
evaluator predicates, scores, and third-person evaluation footage remain
outside this interface, and no historical demonstrations are retrieved.
The runtime never decides whether a step succeeded or what to do next;
these decisions stay with the agent. On the real robot, hardware
implementations replace the tools, while the contracts and the agent stay
the same (Sec.~\ref{sec:real-robot}).

\subsection{Long-Horizon Interaction Without a Fixed Workflow}
\label{sec:continuing}
A long task repeats the same loop across locations and work items, and task
selection and the interpretation of physical effects remain agent decisions.
During transport, a rejected base segment returns its reason, and the agent
can inspect another view or select a different segment. At the destination
it queries the placement region, releases, and inspects the scene. On
returning to the table, it selects new targets from current images. No
policy is trained for any stage. Remaining work is not tracked by a fixed
state machine. The goals the agent declared and the execution history show
which work is unfinished, and new observations show whether earlier work is
still in place, for example whether a placed dish has moved, before the
agent continues.

The agent declares the task's goals with \texttt{record\_progress} and
submits a final assessment through \texttt{finish}. A \texttt{satisfied}
assessment requires each \emph{under}, \emph{on top of}, or \emph{next to}
goal to cite its latest consistent \texttt{inspect\_placement} measurement,
which compares surface points chosen by the agent in current RGB-D.
Containment and other goals use recorded visual evidence and block
completion only when contradicted. The evaluator separately applies native
episode limits and computes official goal satisfaction, regardless of the
agent's final message.\balanceparagraphend

\section{Experiments}
\label{sec:experiments}
We ask four questions: how the complete system compares with an existing
coding agent system, how robot tools and a fixed workflow affect task
completion, how the same design performs in restaurant service and on a real
robot, and where the agent's effort goes.\balanceparagraphend
\begin{figure*}[t]
\centering
\includegraphics[width=\textwidth]{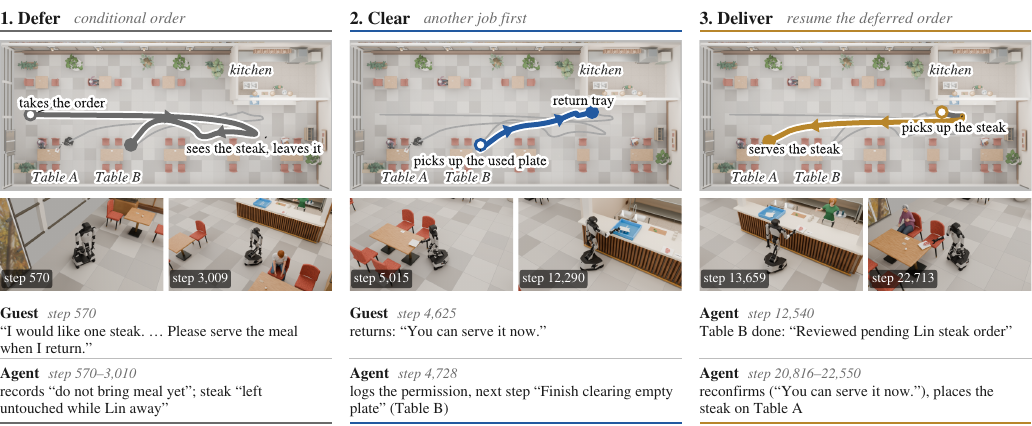}
\caption{\textbf{Qualitative results in restaurant service.} The
agent defers a conditional order, clears Table B after the guest permits
serving, and then delivers the steak. Each column shows one stage: the
robot's path on a top-down view (open circle: start; filled: end; other
stages in gray), two rendered frames, the triggering event, and the agent's
decision quoted from the logs (numbers are steps).}
\label{fig:restaurant-case}
\end{figure*}

\begin{table*}[t]
\centering\maintableformat
\caption{\textbf{Comparison on ten BEHAVIOR tasks.} We report task
progress $Q$ ($\uparrow$). The last column averages the ten task scores.}
\label{tab:controlled}
\begin{tabularx}{\textwidth}{l*{11}{>{\centering\arraybackslash}X}}
\toprule
System & Radio & Trash & Hall. & Plates & Meat & Traps & Eggs & Toys & Furn. & Xmas & \textbf{Mean} \\
\midrule
RLC~\cite{rlc2025} & 0.600 & 0.667 & 0.200 & 0.186 & 0.000 & 0.333 & 0.144 & 0.300 & 0.300 & 0.433 & 0.316 \\
Comet~\cite{comet2025} & 1.000 & 0.767 & 0.500 & 0.000 & 0.000 & 0.000 & 0.244 & 0.000 & 0.375 & 0.000 & 0.289 \\
$\pi_{0.5}$~\cite{pi05} & 0.150 & 0.550 & 0.371 & 0.386 & 0.033 & 0.108 & 0.078 & 0.183 & 0.388 & 0.561 & 0.281 \\
G0.5~\cite{g05} & 0.300 & 0.817 & 0.486 & 0.179 & 0.011 & 0.508 & 0.050 & 0.317 & 0.350 & 0.467 & 0.348 \\
\midrule
RoboHarness~\cite{roboharness} & 0.400 & 0.867 & 0.686 & 0.257 & 0.000 & 0.833 & 0.422 & 0.367 & 0.400 & 0.222 & 0.445 \\
RoboHarness (Astra) & 1.000 & 0.933 & 1.000 & 0.257 & 0.022 & 1.000 & 0.311 & 0.267 & 0.250 & 0.156 & 0.520 \\
\rowcolor{evidenceblue}
\textbf{\method{} (ours)} & 1.000 & 1.000 & 0.857 & 0.800 & 0.022 & 1.000 & 0.200 & 0.967 & 0.500 & 0.467 & \textbf{0.681} \\
\bottomrule
\end{tabularx}
\tablenotes{Hall.: Halloween storage; Plates: plate/food cleanup; Meat: canning meat; Traps: mousetrap placement; Eggs: hiding Easter eggs; Furn.: kitchen furniture; Xmas: Christmas decoration.
Top: learned policies. Bottom: agent methods. Published results for RLC, Comet, $\pi_{0.5}$ (4 epochs), G0.5 (1 epoch), and RoboHarness are taken from RoboHarness Table 3, with ten instances per task (five for RoboHarness). RoboHarness (Astra) and CARIO use Astra high in our evaluation, which runs each system once on each of the five selected instances per task.}
\end{table*}

\subsection{Main BEHAVIOR Comparison}
\paragraph{Setup.}
We evaluate the first ten tasks of RoboHarness's study with five activity
instances each (301, 304, 306, 308, and 310), giving 50 initial
states~\cite{roboharness}. The published rows for RLC, Comet, $\pi_{0.5}$,
G0.5, and RoboHarness keep their original models and evaluation
settings~\cite{rlc2025,comet2025,pi05,g05,roboharness}. All our BEHAVIOR runs
use the R1Pro robot configuration with a head RGB-D camera and two wrist
cameras, the same robot as in RoboHarness~\cite{behavior1k,roboharness}.

\paragraph{Baselines.}
For a controlled
comparison, we run CARIO and RoboHarness on the same 50 instances with the
same model, GPT-6-Astra at high reasoning. Each system uses its own agent,
instructions, and control stack. RoboHarness uses its released task prompts,
which give step-by-step procedures for nine of the ten tasks; CARIO receives
only each task's goal conditions and uses no demonstrations from the
training split. Using one model for both systems removes the model as a source
of the difference.

\paragraph{Results.}
As shown in Table~\ref{tab:controlled}, CARIO achieves a mean $Q$ of 0.681,
outperforming RoboHarness with the same model (0.520), and completes 25 of
the 50 instances against 20. Running RoboHarness with our model raises its
mean $Q$ from 0.445 to 0.520, which narrows but does not close the gap to
CARIO. Without demonstrations, CARIO also
exceeds the learned policies, which are adapted with the challenge
demonstrations (best: 0.348). Two tasks remain hard. On canning meat, no
system exceeds 0.033; in all five CARIO episodes the agent spent the budget
opening the hinged jar lids and keeping the jars upright, and none
filled and closed a jar. On Easter eggs, navigation takes 83\% of the simulated steps, and in
the four failed episodes the robot never reached the basket in the garden:
the agent did not find it, or the base stopped repeatedly on narrow
outdoor routes. Step limits follow
RoboHarness's archived BEHAVIOR2025 values, twice the mean demonstration
length. Appendices~\ref{sec:protocol-supp} and~\ref{sec:published-supp} give per-instance results, the scope of each
published reference, and the metric definitions.

\subsection{Ablation Study}
\label{sec:ablations}
\paragraph{Settings.}
The ablations separate the contribution of the robot tools from that of the
agent's organization. Each condition changes one factor while the model,
controller, completion rule, step budget, and instances stay fixed. \emph{Without
geometry queries} removes \texttt{inspect\_pixel} and
\texttt{inspect\_points}, which return 3D surface points for locating
actions. \texttt{inspect\_placement} remains, but it only tests a
spatial relation. \emph{Without body inspection} removes
\texttt{inspect\_self}, \texttt{preview\_posture}, and
\texttt{review\_approaches}, which render the robot's posture and check
candidate approaches. \emph{Without images after actions} returns no images
after actions. Action reports and robot state remain, and the agent sees the
scene only when it asks for an image. \emph{Structured workflow} retains every tool but follows
ASPIRE's block-by-block debugging protocol~\cite{aspire} without its skill
training or evolutionary search: the agent grows one append-only program,
and every robot request belongs to a numbered code block that is submitted
with a diagnosis of the previous result and runs once. All conditions retain raw RGB-D, calibration, joint
states, the robot model, and Python execution. The information behind each
removed tool therefore remains accessible to the agent. We use instances 301 and 304 of five tasks, fixed before any ablation run.\balanceparagraphend

\paragraph{Results.}
The structured workflow lowers $Q$ from 0.878 to 0.702
(Table~\ref{tab:tool-ablation}) while using 35\% more model calls and 2.4
times the tokens. Even with the same tools, allowing the agent
to decide when to query, act, and run code improves task completion. Removing any
tool group also lowers $Q$, most when images after actions or geometry queries are removed. Removing
body inspection lowers $Q$ the least, to 0.810, yet complete successes still
fall from eight of the ten instances to five.
Per instance, no tool ablation scores higher than CARIO outside Christmas
decorations, where every condition reaches the step limit
(Appendix~\ref{sec:ablation-behavior}).
Because every condition keeps the underlying sensing, these results show
that the way information reaches the agent affects execution. Without images
after actions, the agent could still request any view, yet $Q$ fell to 0.644
and model calls rose from 483 to 594 per episode.
In both cases the agent compensated: without geometry queries it rebuilt
the conversion from pixels to 3D points using raw depth, and without images after actions it
requested an image after almost every motion. What it did not recover was
precise transport. Both conditions lose most on plate/food cleanup, which
requires repeated precise grasping and placement; plated pizzas were dropped,
or the arm reached a joint limit on the way to the refrigerator. Explicit
geometry queries thus matter most in tasks of this kind.\balanceparagraphend

\subsection{Restaurant Service}
\label{sec:restaurant}
\begin{figure*}[t]
\centering
\includegraphics[width=\textwidth]{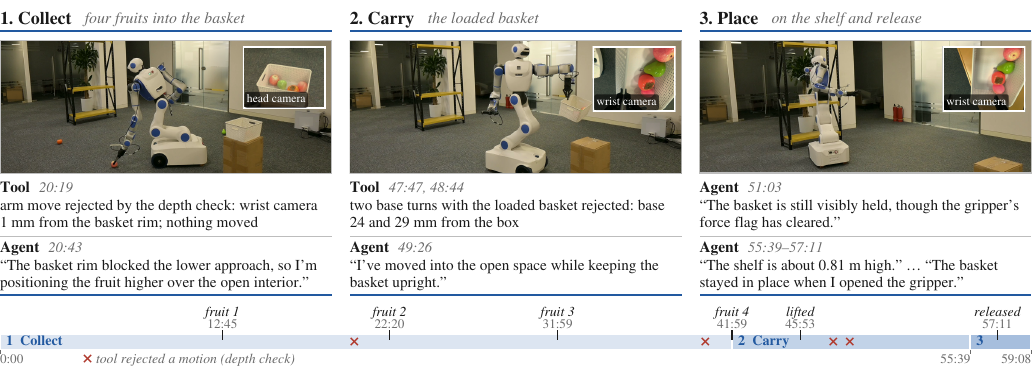}
\caption{\textbf{Real-robot execution.} Top: the three stages
of one 59-minute run, with onboard camera insets (the inset in stage 1 was
taken later than the main photo). Middle: tool rejections and the agent's
responses, quoted from the logs (m:ss). Bottom: timeline of the run with
milestones and the four motions rejected by depth checks. Scene text is
removed for privacy.}
\label{fig:real-robot}
\end{figure*}

\begin{figure*}[t]
\centering
\includegraphics[width=\textwidth]{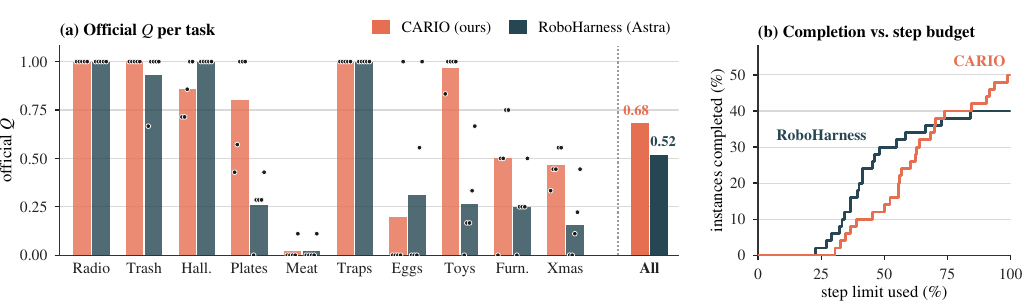}
\caption{\textbf{Comparison with RoboHarness (Astra) on the 50
shared instances.} (a) $Q$ per task. Bars are means over five instances, and
dots are individual instances. (b) Fraction of instances completed within a
given fraction of the step limit.}
\label{fig:main50-analysis}
\end{figure*}

\paragraph{Setting.}
Tasks with a fixed goal state their goal condition. In a service role, by
contrast, the robot has to find specific work as needs become observable
and then carry it out. Work on planning for evolving restaurant
tasks~\cite{evolvingtasks} and proactive robot
assistance~\cite{initiative} motivates evaluating both steps. We build a
restaurant simulation in which guest interaction, meal transport, table
clearing, and dish return share one space (Figure~\ref{fig:overview}).
The robot is responsible for the shift: it should attend to guests as the
situation requires and keep the restaurant ready for further service. The
instruction lists no action sequence. The robot learns of specific needs
through onboard observation or public local interaction, and service
activities share routes, surfaces, objects, and the robot's carrying
capacity. A meal delivery and a clearing need can be pending at the same
time, so the robot must bind each need to its recipient, choose among
competing obligations, and resume work after switching. The agent serves
these needs with the same tools, runtime contracts, and information boundary
as in Section~\ref{sec:method}. Each case declares its initial scene,
instruction, available interaction, any scheduled events, and a finite
service window. The agent never receives the full order list, the event
schedule, or the evaluation state.

\paragraph{Case study.}
Figure~\ref{fig:restaurant-case} follows two jobs in one recorded episode.
A guest at Table A orders a steak to be served after returning. The agent
records this condition and leaves the steak at the kitchen pass, with a used
plate still waiting on Table B. When the guest returns and permits serving, the
agent logs the permission and keeps clearing Table B as its next action. After
returning the used plate, it reviews the pending order and carries the steak
to Table A. At the table, the agent confirms permission once more before
releasing the steak. The order thus stays tied to the same guest while the
agent finishes work at another table. Offline checks verify both that the
objects end up in the intended places and that the steak is served only after
the guest grants permission.\balanceparagraphend

\subsection{Real-Robot Experiment}
\label{sec:real-robot}
We deploy \method{} on a wheeled dual-arm mobile robot that must find four
fruits on the floor, pick each into a basket, and place the loaded basket on
a shelf (Fig.~\ref{fig:real-robot}). The stages depend on one another: the
picks decide when collection is complete, and the filled basket becomes the
next object to manipulate. The agent works in the same persistent coding
session as in simulation, with the same model and with tools adapted to the
hardware. The tools return head, chest, and wrist camera images; a pixel
query returns the surface point in the current base frame from calibrated
depth; the end-effector tool solves coordinated arm and waist motion from
the measured joints; and some motion tools check their path against depth
and return the reason when they reject a motion. After each motion, the
agent uses fresh camera images to check whether the object is held,
released, or resting securely at the placement site.\balanceparagraphend

The agent completed the task in each of three runs without human
intervention, taking about an hour per run; the run in
Fig.~\ref{fig:real-robot} takes 59 minutes. Each time a tool rejected a
motion on a depth check, the agent changed its approach. For the second
fruit, it raised the release point above the basket rim. While carrying the
loaded basket, after two base turns were rejected near a box, it moved into
open space with the basket upright. At the shelf, it estimated the shelf
height as about 0.81\,m, released the basket, and confirmed in the images
that the basket stayed in place. These runs show that the design carries
over to hardware by replacing the tools while the agent stays unchanged. Appendix~\ref{sec:real-robot-supp} describes the hardware tools.\balanceparagraphend

\begin{table}[t]
\centering
\caption{\textbf{Ablation study on robot tools and agent workflow.}
Each row changes one factor relative to CARIO. All rows share the model,
controller, completion rule, step budget, and instances.}
\label{tab:tool-ablation}
\maintableformat
\begin{tabularx}{\columnwidth}{lc*{2}{>{\centering\arraybackslash}X}c>{\centering\arraybackslash}X}
\toprule
Configuration & $Q\uparrow$ & SR$\uparrow$ & Sim.$\downarrow$ & Calls$\downarrow$ & Tok.$\downarrow$ \\
\midrule
\rowcolor{evidenceblue}
\textbf{CARIO} & 0.878 & 80 & 11.4 & 483 & 2.31 \\
$-$ Geometry queries & 0.725 & 30 & 13.4 & 445 & 2.13 \\
$-$ Body inspection & 0.810 & 50 & 13.3 & 472 & 2.42 \\
$-$ Images after actions & 0.644 & 40 & 13.0 & 594 & 2.70 \\
\midrule
$+$ Structured workflow & 0.702 & 40 & 13.2 & 652 & 5.61 \\
\bottomrule
\end{tabularx}
\tablenotes{Ten shared instances: 301 and 304 of Trash, Halloween, Plates, Toys, and Xmas. CARIO values come from the main comparison. Conditions are defined in Section~\ref{sec:ablations}. SR: complete success rate (\%). Sim.\ (simulated minutes), Calls (model requests), and Tok.\ (uncached input plus output, millions; cached input in Appendix~\ref{sec:usage-accounting}) are per-episode means across all runs, including those that did not meet all goal conditions.}
\end{table}

\subsection{Execution Cost and Failure Analysis}
\label{sec:effort}
\paragraph{Where the agent's effort goes.}
Manipulation dominates: across the 50 CARIO episodes it accounts for 48\% of
robot tool calls and 67\% of simulated steps. Much of it is incremental, with
the agent moving the hand step by step from reports and images, like a slow
visual servo. The most common failure is an empty grasp, in which the
gripper closes on nothing while the motion command reports completion. Such
misses leave the robot in a different state from the one its plan assumes.
We count at least 256 of them, in 37 episodes. The agent usually responds within one call, reopening the
hand or stating the failure, but only 63\% of its retry sequences end in a
held grasp. Failed grasps are thus noticed quickly but often not recovered.
A closed-loop grasping tool below the agent could handle this step.

\paragraph{Paired outcomes and step budgets.}
Pairing the instances, CARIO scores higher than RoboHarness on 19 of the 50
and lower on 5 (Fig.~\ref{fig:main50-analysis}a). The gain comes mainly from
toy collection and plate/food cleanup, while RoboHarness scores higher on
Halloween storage and Easter eggs. RoboHarness also finishes earlier: within
half of each step limit it completes 30\% of the instances, against 14\% for
CARIO (Fig.~\ref{fig:main50-analysis}b). It stops gaining after 84\% of the
limit, while CARIO continues to add successes until the end of the budget.
This is consistent with CARIO's slower execution, which checks feedback
after each motion.

\section{Discussion and Limitations}
\paragraph{Scope of the comparisons.}
The external comparison evaluates complete stacks, while the ablations hold
the runtime and controllers fixed. The structured baseline is ASPIRE's
block-by-block loop without skill training. The result therefore shows that,
with these tools, an agent that chooses its own queries, actions, and code
does better than this loop, which also uses more model calls and over
twice the tokens.

\paragraph{Feedback as the main lever.}
The ablations and the effort analysis point in the same direction. Removing
images after actions costs the most, and manipulation takes two thirds of
CARIO's simulated steps, much of it moving the hand in small steps and
checking the result. The most common failure is a physical step that does not
do what was commanded, such as an empty grasp, followed by a retry that does
not fix it. Long-horizon
progress therefore depends less on planning further ahead than on observing
each step and reacting to it, which a coding agent does through tool reports,
images, and code it writes on the spot. The same behavior explains the
step budgets in Section~\ref{sec:effort}: checking after each motion makes
CARIO slower early in an episode, but it keeps adding successes until the
limit. The real-robot run shows the same pattern: after each of the four
motions rejected by depth checks, the agent changed its approach instead of
repeating the command, and it judged every grasp, release, and placement
from new camera images.

\paragraph{Limitations.}
The remaining failures are mostly physical: the agent notices failed grasps
quickly but recovers them in only 63\% of retry sequences, and small
articulated parts such as hinged lids remain difficult. The tools reach the model only through standard tool calls
and Python, so other coding agents can use the same interface.

\paragraph{Learned skills as tools.}
End-to-end policies and CARIO address different parts of the problem. A
learned grasping or articulated-object policy could be registered in the
same tool registry: the agent would choose the target, call the policy, and
check the outcome using the resulting tool report and a fresh observation
before deciding whether to proceed with the task or retry the skill. This would place
closed-loop control where CARIO fails most while keeping the agent's
verification of every step. Long navigation, which takes 83\% of the steps
on the Easter-egg task, could likewise be delegated to a local planner
registered as a tool.

\section{Conclusion}
We presented \method{}, a \emph{simple agent, strong tools} design for
long-horizon mobile manipulation. Without demonstrations or robot-specific
model training, a general coding agent with robot tools
reaches higher task progress on BEHAVIOR than a baseline with the same model,
outperforms a fixed workflow under the same tools, and carries a
multi-stage task on a real wheeled robot. Moving to the real robot required
replacing only the tool implementations; the agent and the runtime contracts
stayed the same. The remaining failures lie in
grasp recovery, small articulated parts, and long outdoor navigation, which
closed-loop grasping and whole-body motion tools could address through
the same interface for tool calls and execution feedback.\balanceparagraphend

\clearpage
\section*{LLM Usage Statement}
A frozen multimodal language model is a component of the robotic agent
studied in this work. OpenAI Codex was also used to assist with software
development, literature organization, and manuscript preparation. The authors
take full responsibility for the content and accuracy of the paper.

{\small
\bibliographystyle{ieeenat_fullname}
\bibliography{references}
}
\clearpage
\appendix
\raggedbottom
\twocolumn[{{\centering\Large\bfseries Appendix\par\vspace{1.5em}}
{\centering
\includegraphics[width=\textwidth]{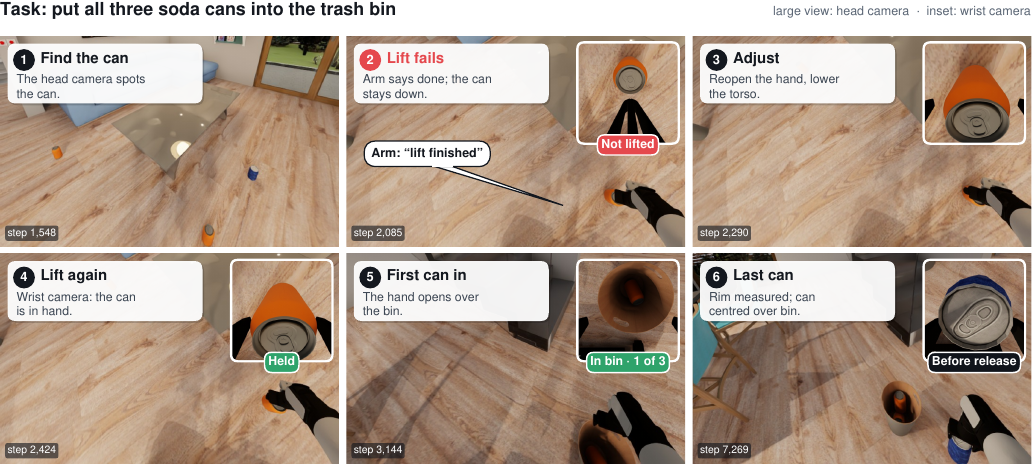}\par
\begin{minipage}{\textwidth}\expandafter\def\csname @captype\endcsname{figure}%
\caption{\textbf{From a failed grasp to three deliveries.}
Six moments from one recorded trash-collection episode (instance 306), read
left to right. Each panel is the head-camera frame returned to the agent,
with the wrist-camera frame from the same step inset at the top right.
Caption cards, status labels, and the speech bubble are added annotations; the
bubble paraphrases the controller report
(\texttt{execution\_completed=true}). The episode finishes with official
$Q=1$; Sec.~\ref{sec:recorded-trace} describes the requests behind the panels.}\label{fig:recorded-timeline}\end{minipage}\par\vspace{1.2em}}
}]
\section{Recorded Execution Trace}
\label{sec:recorded-trace}

\paragraph{Episode.}
Figure~\ref{fig:recorded-timeline} shows the CARIO run on trash collection,
instance 306, from the main comparison. The instruction requires all three
soda cans to be inside the ashcan. The panels are excerpts from one
continuous episode of 142 robot tool requests; simulated time is the control
step divided by 30\,Hz. In this episode the agent submits short Python blocks, each issuing one or a
few robot requests. The
requests, reports, and images described here are those returned to the agent.\balanceparagraphend

\paragraph{Recovery after a failed test lift.}
At step 1,548, a head-camera query places the top of the first can at
$(0.743,-0.252,0.128)$\,m. The agent approaches with the right hand,
closes the gripper with the stated intent ``verify retention with lift,''
and requests a lift to $(0.746,-0.255,0.220)$\,m. At step 2,085 the lift
reports that execution completed and the controller reached its target, but
the returned wrist image shows the can still on the floor. The next block reopens the gripper. The agent
inspects its posture, reads the measured torso joints, previews a small
torso change, and executes two bounded torso adjustments, the second with
the intent ``continue inspected 1.6\,cm descent, can centered and fingers
clear of floor.'' It closes the gripper and requests a new lift to
$(0.756,-0.257,0.250)$\,m. At step 2,424 the wrist image shows the can held,
and the agent retracts it for transport. The torso change is computed in
Python from the measured joint state, not from fixed values.

\paragraph{Final result.}
The first can is released at step 3,104, and the wrist image at step 3,144
shows it inside the bin. The other two cans are delivered in the same way,
and the official evaluator records success ($Q=1$) at step 7,381. The
official score is not available to the agent.

\paragraph{Call and step breakdown.}
We categorize every robot tool call in the 50 CARIO episodes of the main comparison, including calls
issued from code blocks: end-effector, gripper, and bounded joint requests as manipulation; base velocity
segments and base moves as navigation; image, scan, and surface point queries as perception; and posture
or approach previews as body inspection. Of 19,259 calls, manipulation accounts for 48\%, perception
23\%, navigation 17\%, and body inspection 8\%; the rest are waits, progress records, placement checks,
and finish calls. Manipulation takes 67\% of simulated steps and navigation 32\%; manipulation leads in
simulated steps in eight of ten tasks (up to 89\%). Chains of five or more consecutive manipulation calls
contain 45\% of all manipulation calls.\balanceparagraphend

\paragraph{Empty grasps across the 50 episodes.}
We count empty grasps from the per-step commanded gripper state and measured
finger opening, which the evaluator records independently of the agent. A
grasp attempt is a close of at least 20 steps followed by a lift of at least
2\,cm, a base motion, or a stated grasp intent. A grasp is empty when the
summed finger opening, read 45 steps after the close begins, is below 3\,mm
while the close command reports completion. This gives 256 empty grasps
among 499 attempts, in 37 episodes; misses in which other geometry stops the
fingers are not counted, so the figure is a lower bound. After each counted
case, the agent opened the hand in place or stated the failure within a
median of one call. Consecutive empty closes of one arm form 136 retry
sequences, of which 86 (63\%) end in a held grasp. We checked 18 events
against the official video. The episode above contains one counted empty
grasp: the close at step 1,975 settles at zero opening, and the regrasp at
step 2,290 holds.\balanceparagraphend

\section{Implementation and Reproducibility}
\label{sec:protocol-supp}

\subsection{Comparison Conditions}
The main comparison uses ten tasks and five instances per task for
CARIO and our RoboHarness run. The ablation study uses five
tasks (trash, Halloween, plates, toys, and Christmas decorations) with
instances 301 and 304 of each, fixed before any ablation run, giving ten
shared instances under five conditions: full CARIO, without geometry queries,
without body inspection, without images after actions, and structured workflow. Full CARIO reuses its
runs from the main comparison on these instances, whose configuration is identical;
each other condition requires ten matched runs. All results are reported
in Table~\ref{tab:tool-ablation}.

Model and reasoning settings, robot, raw sensing modalities, motion
primitives, controller, instructions, budgets, and coding runtime are shared.
Each condition changes only one factor: one removed query group,
the withheld images after actions, or
the fixed workflow of code blocks. Structured calls and Python remain
available in every condition except the structured workflow, which issues
robot requests only through code blocks. Section~\ref{sec:loop-spec} defines the removal
sets, the workflow, and checks against alternate access paths.

No run uses demonstrations from the training split, and nothing learned in
one episode is carried to another.

\subsection{Information Available to the Agent}
The agent receives onboard RGB-D, proprioception, physical action reports,
and records from the current episode. Current hidden object poses, evaluator predicates,
score queries, and third-person evaluation footage are excluded.

\paragraph{Context management.}
The agent is Codex with GPT-6-Astra at high reasoning, and every condition
uses the same context rule. After each response, the runtime forecasts the
next request's input as the measured input of the latest request plus a
reserve of at least 8k tokens. When the forecast reaches 200k tokens, the
conversation is compacted into a summary by the agent's built-in
compaction at the next action boundary. A fixed message then states that
the scene and files were not reset and that completed physical actions must
not be repeated. Physical actions are not replayed, the episode clock
continues, and workspace files, including the agent's own notes, and the
Python state persist. Episodes in the main comparison were compacted 9.1
times on average (0--20); four never reached the threshold. Because every
request resends the current context, most input tokens are cached, and the
input accumulated over an episode far exceeds the context window, while a
single request stays near or below 200k tokens.\balanceparagraphend

Each episode log contains the instruction, the submitted Python and tool
calls, the observations and reports returned to the agent, any notes the
agent wrote, and the official outcome.
Third-person video can be used for offline annotation; it is not shown to
the agent.\balanceparagraphend

\subsection{Tasks and Instances}
\begin{table}[t]
\centering\footnotesize\tableformat
\caption{\textbf{Task scope and budgets.} Each task uses instances
301, 304, 306, 308, and 310. Step limits follow RoboHarness
Table~4~\cite{roboharness}; demonstration means describe the current dataset.}
\label{tab:primary-tasks}
\setlength{\tabcolsep}{4pt}
\begin{tabularx}{\columnwidth}{@{}Lrr@{}}
\toprule
Task & Demo (s) & Step limit \\
\midrule
Radio & 71.7 & 4,299 \\
Trash collection & 175.6 & 10,535 \\
Halloween storage & 459.6 & 27,664 \\
Plate/food cleanup & 456.5 & 27,392 \\
Canning meat & 394.9 & 23,694 \\
Mousetrap placement & 339.9 & 20,343 \\
Easter eggs & 254.0 & 15,239 \\
Toy collection & 629.7 & 37,781 \\
Kitchen furniture & 298.1 & 17,886 \\
Christmas decorations & 457.3 & 27,437 \\
\bottomrule
\end{tabularx}
\end{table}

All ten tasks use instances 301, 304, 306, 308, and 310. The step caps in
Table~\ref{tab:primary-tasks} are the archived BEHAVIOR2025 values from
RoboHarness, twice the archived mean demonstration
length~\cite{roboharness}; at 30\,Hz, a cap of $M$ steps allows $M/30$\,s of
simulated time. Each task score averages its five instance outcomes, each
from a fresh start.

\subsection{Per-Instance Results and Accounting}
\label{sec:usage-accounting}
Task-level scores appear in Table~\ref{tab:controlled}; this section adds the
instance-level comparison and the usage accounting.

\paragraph{Comparison on shared instances.}
All 50 task--instance pairs are shared. CARIO scores higher on 19 instances, lower on 5, and equal on 26
(17 completed by both, 7 at zero for both, and 2 with equal partial progress); 8 instances are completed
only by CARIO and 3 only by RoboHarness. By task, CARIO is higher on toy collection, plate/food cleanup,
Christmas decorations, kitchen furniture, and trash collection, equal on radio, canning meat, and
mousetrap placement, and lower on Easter eggs and Halloween storage.

\paragraph{Metrics and accounting.}
The primary metric is official $Q$ averaged over tasks, with complete
success rate (SR) reported separately. Paired differences use the same task
and instance. Runtime and token
summaries include failures as well as successes.\balanceparagraphend

Usage records separate uncached input, cached input, and output tokens;
reasoning tokens are counted once, as part of output.
Mean cached input per ablation episode is 50.3M (CARIO); 46.8M, 49.2M, and
63.3M without geometry, body, and images after actions; and 72.3M (structured
workflow), 93--96\% of input in each.

\subsection{Baseline Sources and Comparison Scope}
\label{sec:published-supp}
The primary external reference is RoboHarness's BEHAVIOR study
of ten tasks~\cite{roboharness}. Its published agent uses Qwen3.8-Flash-Next,
human-written task procedures, and five instances per task
(301, 304, 306, 308, 310). The budget is twice the archived mean demonstration
steps. The task selection and exact per-task caps appear in
Table~\ref{tab:primary-tasks}.

The published per-task values in Table~\ref{tab:controlled} are
transcribed from RoboHarness Table~3. Other methods in that table retain
their original backbones and sampling, including ten instances per task
for the learned policies. Our RoboHarness run with Astra is a separate
measurement in our own environment.\balanceparagraphend

ASPIRE~\cite{aspire} is not run as a complete baseline system. Its protocol trains
a skill library, resets and replays seeds while debugging, and evolves programs
across attempts, whereas our protocol permits one run per instance from a fresh start
with no experience carried between instances. Its published BEHAVIOR
results cover single-object pick-up tasks (soda can and radio, 25 held-out
seeds each), not the ten long-horizon tasks used here. We instead test its central agent
organization, the iterative loop of writing and debugging code blocks, as the structured
workflow ablation in Section~\ref{sec:ablations}, with CARIO's tools, controller,
completion rule, and budget held fixed.\balanceparagraphend

Comparisons between complete systems allow different agent and controller
stacks. The ablations keep CARIO's runtime and robot backend and change one tool
group, the images after actions, or the workflow.

\section{Robot Tool Catalog and Interfaces}
\label{sec:tool-catalog}
The coding policy chooses when to query the scene or robot body, preview
a motion, and execute an action. Table~\ref{tab:robot-tools} summarizes the
interface.\balanceparagraphend

\begin{table*}[t]
\centering\footnotesize
\caption{\textbf{Robot interface at a glance.} Eight observation and planning
methods (left); eight action methods and one self-assessment method (right).
The text that follows describes the argument conventions and limits for these tools.}
\label{tab:robot-tools}
\begin{minipage}[t]{.485\textwidth}
\vspace{0pt}
\tableformat\setlength{\tabcolsep}{3pt}
\begin{tabularx}{\linewidth}{@{}p{.40\linewidth}L@{}}
\toprule
Method & Capability \\
\midrule
\multicolumn{2}{@{}l}{\color{cvprblue}\textbf{Scene and geometry}}\\[3pt]
\texttt{observe} & Refresh camera views and robot state. \\
\texttt{get\_rgbd} & Export RGB-D and calibration. \\
\texttt{look} & Crop a current camera image. \\
\texttt{inspect\_pixel} & Measure a visible surface in 3D. \\
\texttt{inspect\_points} & Measure up to eight labeled pixels. \\
\addlinespace[6pt]
\multicolumn{2}{@{}l}{\color{cvprblue}\textbf{Body state and planning}}\\[3pt]
\texttt{inspect\_self} & Render the measured robot posture. \\
\texttt{preview\_posture} & Preview a bounded joint change. \\
\texttt{review\_approaches} & Check candidate arm trajectories for kinematic feasibility. \\
\bottomrule
\end{tabularx}
\end{minipage}\hfill
\begin{minipage}[t]{.485\textwidth}
\vspace{0pt}
\tableformat\setlength{\tabcolsep}{3pt}
\begin{tabularx}{\linewidth}{@{}p{.40\linewidth}L@{}}
\toprule
Method & Capability \\
\midrule
\multicolumn{2}{@{}l}{\color{cvprblue}\textbf{Base movement and search}}\\[3pt]
\texttt{move\_base} & Execute a short velocity command. \\
\texttt{navigate\_base} & Execute a longer velocity segment. \\
\texttt{scan\_surroundings} & Rotate the base and collect views. \\
\texttt{face\_scan\_view} & Turn toward a stored scan view. \\
\addlinespace[6pt]
\multicolumn{2}{@{}l}{\color{cvprblue}\textbf{Manipulation and settling}}\\[3pt]
\texttt{move\_eef} & Command one hand's target pose. \\
\texttt{gripper} & Open or close one gripper. \\
\texttt{adjust\_joints} & Apply a bounded joint adjustment. \\
\texttt{wait} & Hold current controller targets. \\
\addlinespace[6pt]
\multicolumn{2}{@{}l}{\color{cvprblue}\textbf{Self-assessment}}\\[3pt]
\texttt{finish} & Submit the agent's task assessment. \\
\bottomrule
\end{tabularx}
\end{minipage}
\end{table*}

\subsection{How the Agent Uses the Tools}
The agent first reads a short tool index and opens the argument
schema of a method only when it needs one, so it does not load every tool description
on every decision. It chooses a camera, queries current depth or body state,
then issues a motion through the same interface. The runtime returns the
actual outcome and a new observation for subsequent decisions. A program may
compose these calls; tool names do not prescribe the task sequence.

The B1K catalog contains 17 robot methods, including the
\texttt{observe} and \texttt{get\_rgbd} helpers, plus two completion tools.
The \texttt{robot} and \texttt{python\_vm} entrypoints are access paths, not
extra robot capabilities. The method schemas specify permitted requests and
public feedback; they contain no hidden simulator information.

\subsection{Shared Entry Points and Feedback}
The model can issue a structured request through the \texttt{robot} tool or
call \texttt{robot\_client.call} from Python submitted to \texttt{python\_vm}.
Both reach the same dispatcher and keep the same checks on observation
freshness and motion limits.

Coordinates are in meters in the robot's current base frame
($x$ forward, $y$ left, $z$ up), quaternions in $xyzw$ order, angles in
radians, and image coordinates normalized to $[0,1000]$ unless a method
declares otherwise. Each request names the observation it is based on.
Documentation is generated from the same method definitions used for
request validation.

The tool layer adds a short status to the original report:
\emph{returned} for outputs of queries, previews, and self-assessment;
\emph{pending} for accepted but unfinished requests;
\emph{completed} for explicitly completed requested motion;
\emph{interrupted} for partial or interrupted motion;
\emph{rejected} for a request the tool declines; and \emph{unknown} when the
underlying report is insufficient. Original observations, images,
tracking errors, and details of partial execution are preserved.
Python failures retain the structured report. Physical actions are never replayed
automatically after a timeout or exception, because a command may already
have been partly executed; the agent inspects the outcome and chooses how to
continue.

\subsection{Arguments and Motion Limits}
\label{sec:tool-arguments}
\begin{table*}[t]
\centering\footnotesize
\caption{\textbf{Tool arguments and limits.} Hand motion, gripper, and wait
requests accept 1--120 steps. \texttt{observe} and \texttt{inspect\_self} take no tool-specific arguments and use only the arguments common to all requests.}
\label{tab:tool-limits}
\tableformat\setlength{\tabcolsep}{4pt}
\begin{tabularx}{\textwidth}{@{}>{\raggedright\arraybackslash}p{0.17\textwidth}>{\raggedright\arraybackslash}p{0.43\textwidth}L@{}}
\toprule
Method & Arguments & Limits \\
\midrule
\texttt{get\_rgbd} & \texttt{camera} & head, left wrist, or right wrist \\
\texttt{look} & \texttt{camera}, \texttt{bbox} & \texttt{bbox} $=[u_0,v_0,u_1,v_1]$ \\
\texttt{inspect\_pixel} & \texttt{camera}, \texttt{u}, \texttt{v} & -- \\
\texttt{inspect\_points} & \texttt{points} (each \texttt{camera}, \texttt{u}, \texttt{v}, \texttt{label}) & 1--8 points \\
\addlinespace[3pt]
\texttt{preview\_posture} & \texttt{joint\_group}, \texttt{joint\_positions}, \texttt{hand\_mode} & \texttt{hand\_mode}: follow or preserve \\
\texttt{review\_approaches} & \texttt{evidence}, \texttt{candidates} (each \texttt{arm}, \texttt{waypoints}) & 1--4 candidates, 1--3 waypoints each \\
\addlinespace[3pt]
\texttt{move\_base} & \texttt{vx}, \texttt{vy}, \texttt{wz}, \texttt{steps} & 1--30 steps \\
\texttt{navigate\_base} & \texttt{vx}, \texttt{vy}, \texttt{wz}, \texttt{steps} & 1--120 steps; $|v_x|,|v_y|\leq0.15$\,m/s, $|w_z|\leq0.3$\,rad/s \\
\texttt{scan\_surroundings} & \texttt{sweep\_degrees}, \texttt{view\_count} & $[-360,360]$; 2, 3, or 4 views \\
\texttt{face\_scan\_view} & \texttt{view\_id} & a view of the latest scan \\
\addlinespace[3pt]
\texttt{move\_eef} & \texttt{arm}, \texttt{position\_m}, \texttt{quaternion\_xyzw}, \texttt{gripper}, \texttt{steps} & \texttt{gripper}: keep, open, or close \\
\texttt{gripper} & \texttt{arm}, \texttt{gripper}, \texttt{steps} & open or close \\
\texttt{adjust\_joints} & \texttt{joint\_group}, \texttt{joint\_positions}, \texttt{hand\_mode}, \texttt{steps} & at most 0.05\,rad per joint \\
\texttt{wait} & \texttt{steps} & holds current targets \\
\addlinespace[3pt]
\texttt{finish} & \texttt{assessment}, \texttt{reason} & satisfied, unsatisfied, or unknown \\
\texttt{inspect\_placement} & goal, relation, 4 object, 4 reference, and 3 floor pixels & relation assessment with a measurement ID \\
\texttt{record\_progress} & declared goals, updates linked to evidence, optional review & -- \\
\bottomrule
\end{tabularx}
\end{table*}

Table~\ref{tab:tool-limits} lists the arguments and limits of each method.
During an end-effector motion the other hand remains constrained, while the
torso and both arms may move. Previews apply no action. Controller checks
may interrupt a motion or reject an otherwise in-range request. A
\emph{satisfied} assessment needs a progress review after the last physical
action and a consistent placement check for each \emph{under}, \emph{on top
of}, or \emph{next to} goal; the official evaluator determines task success
separately, and neither completion tool reads its predicates.

\subsection{Example Calls}
Image coordinates refer to a current frame chosen by the agent; optional
metadata is omitted.
\begin{quote}\small
\begin{verbatim}
import robot_client as robot
frame = robot.call("observe")
sample = robot.call("inspect_pixel",
    camera="head", u=512, v=608)
reply = robot.call("move_eef", arm="left",
    position_m=target,
    quaternion_xyzw=orientation,
    gripper="keep", steps=60)
\end{verbatim}
\end{quote}
Here \texttt{target} and \texttt{orientation} are chosen by the agent from
current observations. If the motion is interrupted, the agent receives the
report of the partial execution and a new observation; if it completes, the
agent still uses current images to judge whether the object was acquired.

\section{Ablation Details}
\label{sec:loop-spec}
\subsection{Ablation Conditions}
Full CARIO exposes the observation, geometry, body inspection, and action
methods in Table~\ref{tab:robot-tools}, plus the completion tools. Two ablations each remove one
query group from this configuration, a third withholds the images returned
after actions, and a fourth keeps every tool and changes only the agent
workflow:\balanceparagraphend
\begin{itemize}
\item \textbf{Without geometry queries:} remove \texttt{inspect\_pixel} and
\texttt{inspect\_points}. \texttt{inspect\_placement} is retained under the
same completion requirement but returns only the relation status
(consistent, inconsistent, or unknown) and its reason; sampled positions,
heights, and margins are withheld, so it cannot be used as a point query.
Workspace helpers built on these queries are removed with them.
Raw RGB-D, camera calibration, image crops, and ordinary numerical
computation remain accessible. Because a relation verdict still conveys
limited spatial information, this condition measures the added value of
explicit queries for locating actions. It does not remove all geometric
information.\balanceparagraphend
\item \textbf{Without body inspection:} remove \texttt{inspect\_self},
\texttt{preview\_posture}, and \texttt{review\_approaches}. Measured joint
state, the robot URDF with joint limits, and normal action reports remain
accessible, so forward kinematics can be computed directly. The controller retains
its kinematic bounds and safety checks; only posture
rendering on request and hypothetical feasibility queries are removed.\balanceparagraphend
\item \textbf{Without images after actions:} every query tool is retained.
All base, hand, joint, and wait commands return their controller reports (completion, target reached, interruption reason, and
errors) and the measured robot state, but no camera images. Current images
come only from \texttt{observe}, \texttt{get\_rgbd}, or \texttt{look},
which capture the current frame when called. \texttt{scan\_surroundings} and
\texttt{face\_scan\_view} keep their images, since sensing is their
purpose. The agent still returns to the model between actions; only the
automatic images are withheld.
\item \textbf{Structured workflow:} all tools and the completion tools are
retained, and robot access follows ASPIRE's block-by-block protocol. The
policy is one append-only program that grows by numbered code blocks; the
agent submits each block with a short title and a diagnosis of the previous
result. A block runs once in the persistent episode, without resetting the
scene or rerunning earlier blocks, and the agent then receives its output,
the action reports, the images after its robot calls, and the current
observation. Robot requests outside a block are rejected, and Python outside
blocks can only read workspace files. Unlike CARIO, the agent cannot issue a
tool call directly, revise or rerun earlier code, or act without first
stating a diagnosis; a block may still contain one call or many.
\end{itemize}

All conditions use the same completion rule: a \texttt{satisfied}
finish requires a progress review after the last physical action with no
contradicted goal, and each goal resolved through an \texttt{under},
\texttt{on\_top}, or \texttt{next\_to} relation must be backed by a
consistent \texttt{inspect\_placement} check. Handling of
\texttt{unsatisfied} and \texttt{unknown} assessments is also identical.
Differences in outcome or cost therefore
reflect the removed queries, the withheld images, or the fixed workflow, not a changed termination rule.

A removed tool is unavailable through every path: direct tool calls, Python
wrappers, documentation, and helper functions that could return the same
output. No condition uses training-split references. The agent may still
compute a removed quantity from raw observations; we count this as agent behavior.\balanceparagraphend

\paragraph{Matching and analysis.}
All conditions retain the same backbone, reasoning setting, coding session,
workspace, motion primitives, control backend, and budget ceilings.
Tool availability, images after actions, and their documentation are the only declared differences;
no compensating task-specific advice is added to an ablated condition.
Model calls, uncached and cached input, output tokens, and simulated
time are outcomes, and they include failed episodes.

The same ten instances (301 and 304 of five tasks) are shared across all five conditions.
Analysis uses differences per instance and per task. Runs of the full
system are reused only when their complete configuration matches.
Simulated time counts steps until the evaluator records success; an episode
that ends without success is charged the full step limit, including when the
agent stops early.

\subsection{Per-Task Ablation Results and Agent Behavior}
\label{sec:ablation-behavior}
\begin{table}[t]
\centering
\caption{\textbf{Ablation $Q$ per task} (mean of instances 301 and 304).}
\label{tab:ablation-per-task}
\footnotesize\setlength{\tabcolsep}{4pt}
\begin{tabular}{@{}lccccc@{}}
\toprule
Task & CARIO & $-$Geom. & $-$Body & $-$Images & $+$Workflow \\
\midrule
Trash & 1.000 & 0.833 & 1.000 & 0.667 & 0.833 \\
Halloween & 1.000 & 0.786 & 0.929 & 0.857 & 0.857 \\
Plates & 1.000 & 0.286 & 0.786 & 0.143 & 0.429 \\
Toys & 1.000 & 1.000 & 0.833 & 1.000 & 1.000 \\
Xmas & 0.389 & 0.722 & 0.500 & 0.556 & 0.389 \\
\midrule
Mean & 0.878 & 0.725 & 0.810 & 0.644 & 0.702 \\
\bottomrule
\end{tabular}
\end{table}
Table~\ref{tab:ablation-per-task} lists $Q$ per task. Losses concentrate on
plate/food cleanup, which requires carrying plated pizzas into a refrigerator
and bowls into a sink. Without geometry queries, the loss on this task (0.714)
exceeds the combined loss on the other tasks that drop (0.381); without images
after actions, it is 0.857 against 0.476. Removing body inspection gives
smaller losses spread over three tasks. Christmas decorations is the exception; all conditions end this task at
the step limit. The descriptions below come from tool records, the agent's
messages, and the timing of official goal transitions.

\paragraph{Without geometry queries.} In all ten episodes the agent rebuilt
the conversion from pixels to 3D points using raw depth images and camera parameters,
requesting 42--152 depth images per episode, against 0--24 in nine of the ten
CARIO episodes. Motions reported as not completed rose from 152 to 233, and
satisfied goal conditions were later undone 21 times against 12. Three times
the agent reported a goal as achieved from images while the evaluator
recorded it as unmet, which did not occur with CARIO. In both plate/food
episodes a pizza came off its plate during transport.\balanceparagraphend

\paragraph{Without images after actions.} The agent requested an image after
almost every motion (95--99\% of motions in nine of ten episodes), issuing
3,222 image requests in total against 284 for CARIO, while the number of
images the model received was similar (8,606 against 7,348). Withholding
automatic images thus changed how the agent obtained views more than what it
saw. The loss on plate/food cleanup comes from manipulation: in one episode a
wrist joint reached its limit at the refrigerator, and in the other the pizza
repeatedly slipped off the plate during insertion.

\section{Real-Robot Deployment}
\label{sec:portability}
\label{sec:real-robot-supp}
The coding agent is separated from the robot backend. A different platform
supplies observations, proprioception, coordinate transformations, motion
commands, and execution reports through its adapter; kinematics, joint
limits, and control laws remain platform-specific, while the interface seen
by the agent is reused.\balanceparagraphend

The real-robot deployment on a wheeled dual-arm mobile robot keeps the
persistent session of the coding agent and the Python execution environment and
supplies tool documentation adapted to the hardware. The tools return head,
chest, and both wrist camera images, together with joint and gripper
states. A pixel query returns the surface point under the selected pixel in
the current base frame from calibrated depth. The end-effector tool solves
coordinated arm and waist motion from the measured joint state; the base,
head, torso, and grippers are commanded through their own interfaces. Some
motion tools check their path against depth observations internally; when
a check fails, the tool returns the reason for the rejection, and the agent
decides what to do next. The tool documentation states the hardware
constraints. The task is to collect four fruits
from the floor into a basket and place the loaded basket on a shelf
(Fig.~\ref{fig:real-robot}). The agent uses the same GPT-6-Astra model as
in simulation and completed the task in each of three runs without human
intervention, in about an hour per run. In the run shown, which lasts
59 minutes, the tools rejected four motions on depth checks, and each
time the agent changed its approach.

\end{document}